\documentclass[conference]{IEEEtran}
\IEEEoverridecommandlockouts
\usepackage{cite}
\usepackage{amsmath,amssymb,amsfonts}
\usepackage{graphicx}
\usepackage{textcomp}
\usepackage{xcolor}
\usepackage{booktabs}
\usepackage{multirow}
\usepackage{url}
\usepackage{url}
\usepackage{tabularx}
\newcolumntype{Y}{>{\centering\arraybackslash}X}
\usepackage{balance}
\usepackage[table]{xcolor}
\usepackage{tabularx}
\usepackage{booktabs}

\renewcommand{\arraystretch}{1.3}   

\begin{document}

% Camera-ready: public code repository.
\newcommand{\repourl}{\url{https://github.com/haderinko/IEEE-BIBM##citation}}
\title{Knowing When to Ask: Multi-LLM Disagreement for Biomedical Mapping Review}
%\title{Knowing When to Ask: Multi-LLM Disagreement for Human-in-the-Loop Biomedical Concept Mapping}

\author{%
\IEEEauthorblockN{Hussein Aderinko\IEEEauthorrefmark{1}, Abodunrin Ojetola\IEEEauthorrefmark{2}, Shibbir Ahmed\IEEEauthorrefmark{1}}
\IEEEauthorblockA{%
\IEEEauthorrefmark{1}Texas State University, San Marcos, TX, USA \\
\IEEEauthorrefmark{2}Rutgers Robert Wood Johnson Medical School, New Brunswick, NJ, USA \\
\{adekola.aderinko, shibbir\}@txstate.edu, \quad aao132@rwjms.rutgers.edu}%
}

\maketitle

% Suppress IEEEtran em-dash for consecutive same-author entries (print full name)
\bstctlcite{BSTcontrol}

% =========================================================================
\begin{abstract}
Assessing the quality of concept mappings to the Observational Medical Outcomes Partnership (OMOP) Common Data Model using the five mapping-relation categories of the Simple Standard for Sharing Ontological Mappings (SSSOM) requires expert judgment, making large-scale assessment difficult. We investigate large language models (LLMs) for this task through a \emph{selective-prediction} framework, using a benchmark of 220 expert-graded mappings. We find that the strongest individual model (Claude, 80.9\% accuracy) performs at least as well as a four-model jury (77.3\%), with near-identical semantic cost-weighted Cohen's $\kappa$ (0.840 vs.\ 0.835). This pattern holds across five cost matrices. For this mixed-capability panel under the tested token budget, majority voting did not improve accuracy over its strongest member. We also find that disagreement among models, measured by vote margin, provides a stronger signal for selective abstention than verbalized confidence, retaining higher selective accuracy at matched coverage (e.g., 0.87 vs.\ 0.80 at 80\% coverage). However, this in-sample advantage did not survive held-out threshold selection, limiting conclusions about its practical effectiveness. These findings suggest that model disagreement may help prioritize mappings for expert review, although larger datasets are needed to establish its reliability. We contextualize the results using inter-curator agreement ($\kappa = 0.617$ on 34 overlapping mappings) and release the benchmark, prompts, cost matrix, and analysis code at \repourl.
\end{abstract}


% =========================================================================
\section{Introduction}
\label{sec:intro}
% =========================================================================

Federated biomedical research depends on mapping locally recorded clinical terms to a shared vocabulary. The Observational Health Data Sciences and Informatics (OHDSI) community does this through the Observational Medical Outcomes Partnership (OMOP) Common Data Model, where each observation resolves to a standard concept identifier so that data from different sites can be analyzed together. A mapping that is subtly wrong can change what a source term means and quietly corrupt every analysis built on it.

Quality here is not binary. Each mapping is assigned one of five predicates from the Simple Standard for Sharing Ontological Mappings (SSSOM)~\cite{matentzoglu2022sssom}: \textit{exact}, \textit{close}, \textit{narrow}, \textit{broad}, or \textit{related}. Each predicate names the semantic relation between source and target, and we treat agreement with the expert's label as the measure of quality. These tiers are not interchangeable. \textit{Narrow} and \textit{broad} point in opposite directions of subsumption, and a \textit{related} match shares clinical context without being equivalent, so confusing them is a semantic error, not a near miss. Telling the tiers apart takes a domain expert; in current practice a single curator assigns them one row at a time, and large mapping efforts can accumulate tens of thousands of rows that are slow to review~\cite{ohdsi2020}.

Large language models could help. Work on LLM-as-judge~\cite{zheng2023judging} and on juries of several models~\cite{verga2024replacing} reports that pooling judgments reduces the bias of any single model. Whether that carries over to concept-mapping quality is less clear. In our experiments a four-model jury does not beat the strongest single model; the panel mixes strong and weak judges, so we do not read this as evidence that ensembling fails in general, only as a question about whether a jury earns its cost on this task.

Accuracy on its own is the wrong target. The real question is not which model is most accurate, but which rows a curator should look at. We therefore treat mapping-quality assessment as \emph{selective prediction}~\cite{elyaniv2010,geifman2017selective}: the system commits to the mappings it is confident about and routes the rest to a human. We measure this with risk--coverage curves, comparing signals at matched coverage. Our main finding is that disagreement among the models flags uncertain rows better than the models' own stated confidence; the gain we see when tuning the threshold, however, does not hold up on held-out data, so we offer it as a lead worth a larger benchmark rather than a deployable rule.

\noindent\textbf{Contributions.}
\begin{itemize}
    \item \textbf{C1.} We formulate OMOP/SSSOM mapping-quality review as \emph{selective triage}, cleanly separating the \emph{labeling model} from a multi-model \emph{disagreement monitor} used only to decide which rows a curator should review.
    \item \textbf{C2.} On a 220-row benchmark: (i) a strong single model is at least comparable to a four-model jury, numerically similar on cost-$\kappa$ across five weightings and not a robust accuracy win; and (ii) vote-margin disagreement triages hard rows better than verbalized confidence at matched coverage (0.87 vs.\ 0.80 selective accuracy at 80\% coverage), but its operating-point gain does not survive a held-out split at this sample size.
    \item \textbf{C3.} We release a 220-mapping expert-graded OMOP/SSSOM benchmark with a semantic error analysis of the \emph{close}-tier ambiguity and an inter-curator agreement estimate.
\end{itemize}

% \begin{figure}[b]
% \centering
% \fbox{\begin{minipage}{0.95\columnwidth}
% \footnotesize
% \textbf{What this paper does and does not show.}
% \emph{Does:} (1) frames OMOP/SSSOM review as selective triage with a labeler/monitor split; (2) releases a 220-row expert-graded benchmark; (3) shows disagreement is a more discriminative \emph{in-sample} abstention signal than verbalized confidence.
% \emph{Does not:} (1) establish a single model beats a jury (the accuracy gap is fragile, cost-$\kappa$ near-identical); (2) give a validated deployment threshold (held-out gain $\approx 0$ at this size); (3) test a matched-strength jury or external curated data. Findings are preliminary; the durable contributions are the framing and the benchmark.
% \end{minipage}}
% \end{figure}
\noindent\textbf{Scope of the findings.}
This paper frames OMOP/SSSOM mapping review as selective
triage, separates the labeling model from the disagreement
monitor, and releases a 220-mapping expert-graded benchmark.
The results suggest that disagreement can help identify
difficult mappings in-sample, but do not establish that a
single model outperforms a jury or provide a validated
deployment threshold: the accuracy difference is sensitive
to label changes, and threshold selection yielded negligible
held-out gains. We did not evaluate a matched-strength jury
or an expert-curated external benchmark. The empirical
findings are preliminary; the main contributions are the
problem formulation and the benchmark.

% =========================================================================
\section{Related Work}
\label{sec:related}
% =========================================================================
SSSOM~\cite{matentzoglu2022sssom} provides a machine-readable format and mapping-relation predicates (from \texttt{skos:exactMatch} to \texttt{skos:relatedMatch}) widely used for OMOP vocabulary work. In OHDSI practice, Usagi~\cite{usagi} retrieves candidate OMOP concepts and a human curator selects the target and assigns a tier~\cite{ohdsi2020}; this per-row human work is the community's structural bottleneck, and our aim is to prioritize which rows warrant it, not to replace curation. LLM-as-judge was formalized by MT-Bench~\cite{zheng2023judging}; juries of multiple judges mitigate single-model bias~\cite{verga2024replacing}, but this literature targets open-ended generation, whereas our label space is a small ordinal set with directional semantics and our concern is selective abstention. Selective prediction~\cite{chow1970,elyaniv2010,geifman2017selective} equips a classifier with an abstention option evaluated on a risk--coverage curve; verbalized confidence is most trustworthy when calibrated~\cite{tian2023just}, though even uncalibrated scores can still rank errors, and reasoning-model APIs that suppress token log-probabilities make label-based uncertainty attractive. To our knowledge no prior work combines selective prediction with LLM juries for biomedical vocabulary curation.

% =========================================================================
\section{Problem Formulation}
\label{sec:problem}
% =========================================================================
Let $\mathcal{L} = \{\text{exact}, \text{close}, \text{narrow}, \text{broad}, \text{related}\}$ be the SSSOM label set. Each input $x$ is a mapping row (source term, target concept name, OMOP id, target vocabulary) with expert gold $y^* \in \mathcal{L}$. We deliberately separate two roles usually conflated in a jury. The \emph{labeling model} $f_\ell : \mathcal{X} \rightarrow \mathcal{L}$ produces the committed tier; in our recommendation $f_\ell$ is a single strong model. Independently, a panel of $N$ LLMs $\{f_1,\ldots,f_N\}$ each return a tier $\hat{y}_n$; these define a row-level \emph{disagreement monitor}
\begin{equation}
u(x) = 1 - \tfrac{1}{N}\max_{\ell \in \mathcal{L}} \bigl|\{\, n : \hat{y}_n = \ell \,\}\bigr|,
\end{equation}
the vote-margin uncertainty (0 when unanimous, larger as the panel splits). A triage policy $\pi_\tau$ routes each row using the monitor and a threshold $\tau$:
\begin{equation}
\pi_\tau(x) =
\begin{cases}
\text{commit } f_\ell(x) & \text{if } u(x) \le \tau, \\
\text{abstain (route to curator)} & \text{otherwise.}
\end{cases}
\end{equation}
Crucially, the committed label is $f_\ell(x)$, not a jury aggregate: the panel influences \emph{which} rows are committed, never \emph{what} label they receive. As a baseline we also consider the conventional jury-as-labeler design, in which an aggregator over $\{\hat{y}_n\}$ both labels and abstains on ties. Policy quality is summarized by coverage $c(\tau)=\Pr[u(x)\le\tau]$ and selective risk $r(\tau)=\Pr[f_\ell(x)\ne y^*\mid u(x)\le\tau]$; sweeping $\tau$ traces the risk--coverage curve, along which we compare uncertainty signals at matched coverage.

% =========================================================================
\section{Method}
\label{sec:method}
% =========================================================================
Our method uses LLM judgments, semantic error costs, and
disagreement signals to flag mappings for human review.

\textbf{Jury protocol.} We deploy four frontier judges (Claude Opus 4.7, GPT-5.5, DeepSeek V4 Pro, Llama 4 Maverick), each queried with an identical prompt at temperature $0$, blind to the gold label, returning a two-field response (\texttt{LABEL}, \texttt{CONFIDENCE 0--100}) in one call. Malformed output (missing field or out-of-vocabulary tier) is recorded \textsc{unknown} and counted as a miss.

\textbf{Semantic cost matrix.} Because the tiers are directional, we score errors with a semantic cost matrix $C$ (Table~\ref{tab:cost_matrix}): wrong-direction confusions (\textit{narrow}$\leftrightarrow$\textit{broad}) and identity inversions (\textit{exact}$\leftrightarrow$\textit{related}) carry a large penalty; adjacencies are mild. $C$ defines our headline cost-weighted $\kappa$. The ordinal ordering of the tiers (used for quadratic $\kappa$) and the specific cost values in $C$ are study-specific choices, not prescribed by SSSOM. We use $C$ as an \emph{evaluation} instrument; we also test confidence-weighted and cost-sensitive aggregators but do not claim either as a winning labeler.

% \begin{table}[t]
% \centering
% \caption{Semantic SSSOM cost matrix $C[\text{gold},\text{pred}]$; directional ($\textit{narrow}\leftrightarrow\textit{broad}$) and inversion ($\textit{exact}\leftrightarrow\textit{related}$) errors cost most.}
% \label{tab:cost_matrix}
% \begin{tabularx}{\columnwidth}{|l|Y|Y|Y|Y|Y|}
% \hline
%  & \textbf{exact} & \textbf{close} & \textbf{narrow} & \textbf{broad} & \textbf{related} \\ \hline
% \textbf{exact}   & 0 & 1 & 4 & 4 & 9 \\ \hline
% \textbf{close}   & 1 & 0 & 2 & 2 & 4 \\ \hline
% \textbf{narrow}  & 4 & 2 & 0 & 9 & 4 \\ \hline
% \textbf{broad}   & 4 & 2 & 9 & 0 & 4 \\ \hline
% \textbf{related} & 9 & 4 & 4 & 4 & 0 \\ \hline
% \end{tabularx}
% \end{table}

% \begin{table}[t]
% \centering
% \caption{Semantic SSSOM cost matrix $C[\text{gold},\text{pred}]$; directional ($\textit{narrow}\leftrightarrow\textit{broad}$) and inversion ($\textit{exact}\leftrightarrow\textit{related}$) errors cost most.}
% \label{tab:cost_matrix}
% \begin{tabularx}{\columnwidth}{|l|*{5}{>{\raggedleft\arraybackslash}X|}}
% \hline
%  & \textbf{exact} & \textbf{close} & \textbf{narrow} & \textbf{broad} & \textbf{related} \\ \hline
% \textbf{exact}   & 0 & 1 & 4 & 4 & 9 \\ \hline
% \textbf{close}   & 1 & 0 & 2 & 2 & 4 \\ \hline
% \textbf{narrow}  & 4 & 2 & 0 & 9 & 4 \\ \hline
% \textbf{broad}   & 4 & 2 & 9 & 0 & 4 \\ \hline
% \textbf{related} & 9 & 4 & 4 & 4 & 0 \\ \hline
% \end{tabularx}
% \end{table}

\begin{table}[t]
\centering
\caption{Semantic SSSOM cost matrix $C[\text{gold},\text{pred}]$ (rows gold, cols pred); bold marks the top penalty (9).}
\label{tab:cost_matrix}

\begingroup
\small
\renewcommand{\arraystretch}{1.18}
\setlength{\tabcolsep}{4pt}
\arrayrulecolor{black!35}

\begin{tabularx}{\columnwidth}{
|>{\columncolor{gray!10}}l|
*{5}{>{\raggedleft\arraybackslash}X|}}
\hline
\rowcolor{gray!20}
\textbf{Gold}
& \textbf{exact}
& \textbf{close}
& \textbf{narrow}
& \textbf{broad}
& \textbf{related} \\ \hline

\textbf{exact}
& 0 & 1 & 4 & 4
& \cellcolor{gray!25}\textbf{9} \\ \hline

\textbf{close}
& 1 & 0 & 2 & 2 & 4 \\ \hline

\textbf{narrow}
& 4 & 2 & 0
& \cellcolor{gray!25}\textbf{9}
& 4 \\ \hline

\textbf{broad}
& 4 & 2
& \cellcolor{gray!25}\textbf{9}
& 0 & 4 \\ \hline

\textbf{related}
& \cellcolor{gray!25}\textbf{9}
& 4 & 4 & 4 & 0 \\ \hline
\end{tabularx}
\endgroup
\end{table}

\textbf{Uncertainty signals.} We compare three row-level signals for $u(x)$. \emph{Vote margin} $1-k^*/N$ ($k^*$ = votes for the plurality label, $N$ = valid non-\textsc{unknown} responses; labels only) is the panel's distance from consensus on its most frequent label; despite the name it is a plurality disagreement, not a top-two margin. 
\emph{Vote entropy} is the normalized Shannon entropy of the vote distribution. \emph{Mean confidence} is $1-\frac1N\sum_n c_n$, each $c_n$ rescaled from $[0,100]$ to $[0,1]$; \textsc{unknown} responses are excluded and reduce $N$. Confidences are recalibrated via Platt scaling~\cite{platt1999probabilistic} on a held-out fold; recalibration helps unevenly across judges (Section~\ref{sec:results}).

\begin{table}[!t]
\centering
\caption{Aggregation ablation (220 rows); no rule exceeds Claude's accuracy (0.81, unrounded). $\kappa$ on committed rows (majority 209, others 220).}
\label{tab:agg}

\begingroup
\small
\setlength{\tabcolsep}{4pt}
\renewcommand{\arraystretch}{1.18}
\arrayrulecolor{black!35}

\begin{tabularx}{\columnwidth}{|>{\columncolor{gray!10}\raggedright\arraybackslash}X|r|r|r|r|}
\hline
\rowcolor{gray!20}
\textbf{Aggregation}
& \textbf{Accuracy}
& \boldmath$\kappa_{\mathrm{quad}}$
& \boldmath$\kappa_{\mathrm{cost}}$
& \textbf{Abstained} \\ \hline

Majority (with abstain)
& 0.77 & 0.89 & 0.84 & 11 \\ \hline

Confidence-weighted
& 0.80 & 0.88 & 0.82 & 0 \\ \hline

Cost-sensitive ordinal
& 0.80 & 0.88 & 0.83 & 0 \\ \hline
\end{tabularx}

\endgroup
\end{table}

% =========================================================================
\section{Experimental Setup}
\label{sec:setup}
% =========================================================================
\textbf{Benchmark.} Our benchmark is 220 concept mappings sampled from AI-READI~\cite{aireadi,aireadi_paper}, a public multimodal biomedical dataset whose data dictionary maps local clinical (REDCap) terms to OMOP standard concepts, stratified across all five tiers (94 exact, 26 close, 24 narrow, 27 broad, 49 related; the imbalance reflects source-table prevalence). Each row was graded by a domain-expert curator with a per-row confidence; a \emph{second} independent curator re-graded a 34-row overlap blind, giving an inter-curator agreement estimate. We release the CSV, labels, confidences, seeds, and a SHA-256 hash. As an external probe we also derive 80 rows (40 exact, 40 close) from the OHDSI Athena \texttt{CONCEPT\_RELATIONSHIP} release via a fixed rule (\texttt{Maps to}$\to$\emph{exact}, \texttt{Concept replaces}$\to$\emph{close}); this gold is heuristic, not curated, considered as a failure-mode probe.

\textbf{Models and metrics.} Judges are accessed via OpenRouter (\texttt{temperature=0}, \texttt{max\_tokens=500}, \texttt{reasoning.effort=minimal}); the tight budget interacts with reasoning-model brittleness (Section~\ref{sec:results}). We report total accuracy (\textsc{abstain}/\textsc{unknown} as misses), Cohen's $\kappa$ (unweighted, quadratic, cost-weighted), risk--coverage curves, and calibration (ECE). We give 95\% bootstrap CIs ($n{=}1000$) for headline accuracies; per-tier and $\kappa$ point estimates are reported without intervals given small per-tier counts. McNemar's exact test compares the jury to the best single judge on paired predictions.

% =========================================================================
\section{Results}
\label{sec:results}
% =========================================================================

\textbf{Inter-curator agreement.} On the 34-row overlap, the two curators agree on 70.6\% of rows (unweighted $\kappa$ 0.617; cost-weighted 0.757). The model's agreement with the primary curator (cost-$\kappa$ 0.840) and the inter-curator estimate (0.757) are on different row sets (220 vs.\ 34), so we do not compare them directly; we do not claim the model reaches or exceeds human performance, and note the alternative reading that it may over-agree with one curator's idiosyncrasies. On the small subset the curators agree least on \textit{close} (1/5), the tier the models also struggle with, but with only 5 \textit{close} rows this is suggestive, not definitive.

\textbf{Main comparison.} Table~\ref{tab:main_comparison} reports the headline metrics. Claude leads on accuracy (0.809) and matches the jury on cost-$\kappa$ (0.840 vs.\ 0.835); the four-model jury (0.773) does not improve on the best single model. We are deliberately cautious about this comparison. The paired accuracy difference is nominally significant (McNemar $p=0.021$) but rests on only 10 discordant pairs (9 jury-miss/Claude-right vs.\ 1), 6 of the 9 being \textit{close}-tier where gold is least reliable; it is not robust: reversing two \textit{close} labels raises $p$ to 0.34. On cost-$\kappa$, Claude scores 0.840 over all 220 rows and 0.853 on the jury's 209 committed rows, versus the jury's 0.835; on the matched rows the single model is at least as strong as the jury, and across five cost matrices (each method on its valid rows) the two stay within 0.005 (Table~\ref{tab:costsens}). We therefore claim only that the strong single model is \emph{at least comparable}. The weaker judges, DeepSeek (0.650, with 35 malformed responses under our token budget) and Llama (0.664), pull the majority vote below Claude's labels; an ablation confirms this is not a DeepSeek artifact (Claude+GPT 0.777, Claude+GPT+Llama 0.791, all below Claude's 0.809). No aggregation rule recovers Claude's accuracy, though confidence-weighted (0.800) and cost-sensitive (0.805) aggregation lie within its bootstrap CI (Table~\ref{tab:agg}), so the best aggregation rule and the best single model are numerically close; the ``jury does not help'' effect is specifically relative to plain majority-with-abstain.

\begin{table}[t]
\centering
\caption{Main comparison (220 rows); brackets are 95\% bootstrap CIs. $\kappa$ on committed rows (Claude 220, jury 209); McNemar vs.\ jury.}
\label{tab:main_comparison}

\begingroup
\small
\setlength{\tabcolsep}{4.9pt}
\renewcommand{\arraystretch}{1.18}
\arrayrulecolor{black!35}

\begin{tabularx}{\columnwidth}{|>{\columncolor{gray!10}}l|>{\raggedleft\arraybackslash}X|r|r|r|r|}
\hline
\rowcolor{gray!20}
\textbf{Method}
& \textbf{Accuracy}
& \boldmath$\kappa_{\mathrm{unw}}$
& \boldmath$\kappa_{\mathrm{quad}}$
& \boldmath$\kappa_{\mathrm{cost}}$
& \boldmath$p$ \\ \hline

\textbf{Claude}
& \shortstack[r]{0.81\\{[0.75, 0.86]}}
& 0.74 & 0.89 & 0.84 & 0.021 \\ \hline

\textbf{GPT}
& \shortstack[r]{0.79\\{[0.73, 0.85]}}
& 0.71 & 0.87 & 0.82 & 0.289 \\ \hline

\textbf{Jury}
& \shortstack[r]{0.77\\{[0.71, 0.83]}}
& 0.73 & 0.89 & 0.84 & --- \\ \hline

\textbf{Llama}
& \shortstack[r]{0.66\\{[0.60, 0.73]}}
& 0.57 & 0.80 & 0.71 & $<0.001$ \\ \hline

\textbf{DeepSeek}
& \shortstack[r]{0.65\\{[0.59, 0.71]}}
& 0.67 & 0.87 & 0.79 & $<0.001$ \\ \hline
\end{tabularx}

\endgroup
\end{table}

\begin{table}[t]
\centering
\caption{Agreement ($\kappa$) under five cost matrices (2 d.p.). Claude 220 rows, jury 209 committed; not matched-row comparisons.}
\label{tab:costsens}

\begingroup
\small
\setlength{\tabcolsep}{6pt}
\renewcommand{\arraystretch}{1.18}
\arrayrulecolor{black!35}

\begin{tabularx}{\columnwidth}{|>{\columncolor{gray!10}\raggedright\arraybackslash}X|r|r|}
\hline
\rowcolor{gray!20}
\textbf{Cost matrix}
& \textbf{Claude}
& \textbf{Jury} \\ \hline

Original semantic costs
& 0.84 & 0.84 \\ \hline

Linear ordinal
& 0.83 & 0.83 \\ \hline

Quadratic ordinal
& 0.89 & 0.89 \\ \hline

Flat 0/1 (unweighted)
& 0.74 & 0.73 \\ \hline

Mild directional
& 0.82 & 0.82 \\ \hline
\end{tabularx}

\endgroup
\end{table}

\begin{figure}[t]
\centering
\includegraphics[width=\columnwidth]{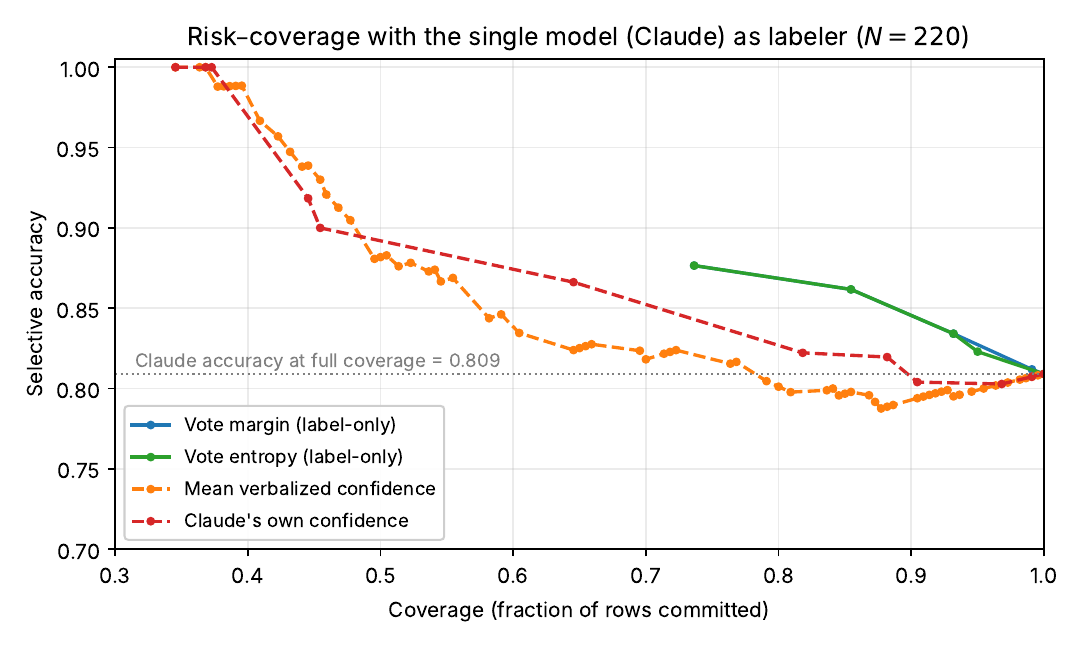}
\caption{Risk--coverage, Claude as labeler ($N{=}220$); label-only signals beat confidence over the shared range (0.87 vs.\ 0.80--0.83 at 80\%, interpolated).}
\label{fig:rc}
\end{figure}

\textbf{Disagreement as a triage signal.} Fig.~\ref{fig:rc} plots selective accuracy against coverage when Claude supplies the committed label and each uncertainty signal only decides which rows to commit, so every curve reaches Claude's full-coverage accuracy of 0.809. Vote margin is discrete (a four-judge panel yields few distinct values), so it operates only at a handful of coverage levels above $\approx$0.74; Fig.~\ref{fig:rc} interpolates linearly between these attainable points (equivalently, expected accuracy under random tie-breaking), whereas the continuous confidence signals extend lower. We compare signals only over the coverage they share and do not extrapolate into unreachable coverage. On $[0.74,1.0]$ the label-only signals (vote margin, vote entropy) attain lower mean selective risk ($\approx$0.15, the coverage-weighted mean of $1-$ selective accuracy over the interval) than mean verbalized confidence (0.20) or the model's own confidence (0.18); at 80\% coverage (interpolated for the discrete signals, as exactly 80\% is unattainable) vote-margin triage retains 0.87 selective accuracy versus 0.80 and 0.83. The advantage persists when verbalized confidence is binned to four equal-frequency levels (quartiles) to match the panel's granularity (0.15 vs.\ 0.18--0.19 mean risk). The underlying effect is a large in-sample one: Claude scores 0.82 on the 209 rows where the jury does not abstain versus 0.55 on the 11 rows where it splits (Wilson 95\% CIs [0.77,0.87] and [0.28,0.79]; the split-row estimate is wide). But it is in-sample: over five 70/30 splits, selecting the vote-margin threshold on the training fold and applying it to the test fold yields a negligible out-of-sample gain (mean $+0.00$), as the selected threshold commits on essentially all test rows. We therefore present disagreement-based triage as a promising but unconfirmed signal requiring a larger benchmark.

\begin{figure}[t]
\centering
\includegraphics[width=0.92\columnwidth]{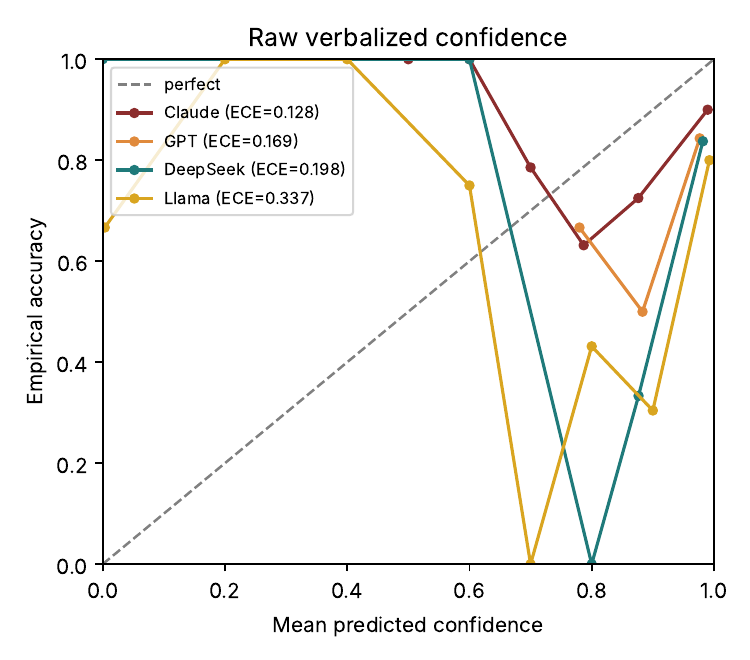}
% NEW
\caption{Reliability of raw verbalized confidence; imperfectly calibrated across judges (perfect = dashed diagonal).}
\label{fig:reliability}
\end{figure}

\begin{figure}[t]
\centering
\includegraphics[width=0.92\columnwidth]{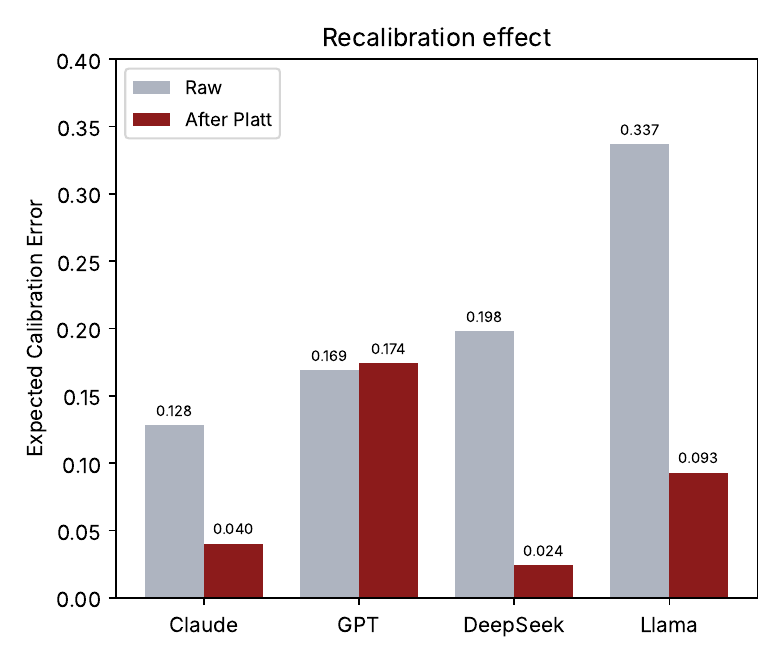}
\caption{ECE before and after Platt scaling; 3 judges improve, GPT does not.}
\label{fig:recalib}
\end{figure}

\begin{figure}[t]
\centering
\includegraphics[width=\columnwidth]{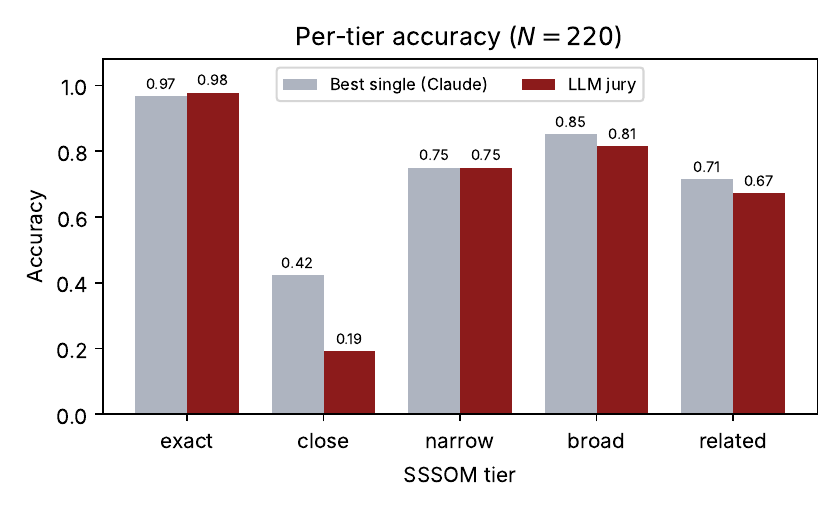}
% NEW
\caption{Per-tier accuracy (Claude vs.\ jury). Only \textit{close} collapses (jury 0.19 vs.\ Claude 0.42).}
\label{fig:pertier}
\end{figure}

\textbf{Per-tier collapse.} Fig.~\ref{fig:pertier} shows per-tier accuracy. The jury recovers four tiers reasonably (\textit{exact} 0.98, \textit{broad} 0.81, \textit{narrow} 0.75, \textit{related} 0.67) but the ordinal middle \textit{close} collapses to 0.19 (5 of 26). The jury is worse than Claude alone on \textit{close} (0.19 vs.\ 0.42), because the weaker judges outvote Claude's better judgments, an illustration of why, on this panel, majority voting does not help on the hardest tier. Given only 26 \textit{close} rows we treat this as illustrative. A SapBERT embedding baseline~\cite{liu2021self} (thresholds fit in-sample, so an optimistic upper bound) reaches accuracy 0.673 and \emph{also} collapses on \textit{close} (0.19) while failing the directional tiers (\textit{narrow} 0.25, \textit{broad} 0.15); a majority-class baseline reaches 0.427. All four judges' verbalized confidences are imperfectly calibrated (Fig.~\ref{fig:reliability}; ECE 0.128--0.337), and Platt recalibration helps unevenly across judges (Fig.~\ref{fig:recalib}), reinforcing the preference for label-only signals over confidence-based ones.


\textbf{External probe.} On the 80-row OHDSI probe the jury matches the heuristic label on 30/40 \textit{exact} rows but only 4/40 \textit{close}. We flag a circularity: the OHDSI \textit{close} gold derives from \texttt{Concept replaces}, which is a deprecation relation, not a true closeMatch, so divergence here is equally consistent with ``models fail on close'' and ``the heuristic gold is wrong,'' and the probe cannot separate the two. We therefore report it only as a divergence-from-heuristic observation, not as confirmation of the failure mode.

% =========================================================================
\section{Discussion and Limitations}
\label{sec:discussion}
\begin{figure}[t]
\centering
\includegraphics[width=\columnwidth]{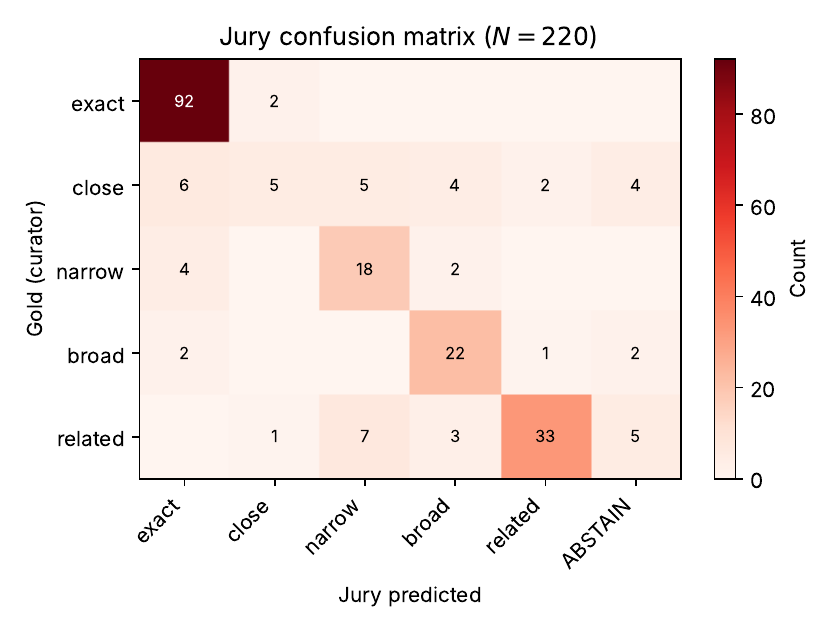}
% NEW
\caption{Jury confusion matrix ($N{=}220$); gold-\textit{close} rows scatter rather than concentrate.}
\label{fig:confusion}
\end{figure}

% =========================================================================
\textbf{The ordinal-middle collapse.} The dominant failure is a pattern consistent with difficulty distinguishing \textit{close} mappings. The jury confusion matrix (Fig.~\ref{fig:confusion}) is diagnostic: gold \textit{close} rows do not cluster near an ordinal neighbor but scatter across \textit{exact}, \textit{narrow}, \textit{broad}, and \textit{related}, the signature of a missing distinction rather than a systematic offset. For a representative row, with source ``\emph{Participant's dominant hand}'' mapped to target ``\emph{Dominant hand [PhenX]}'', the curator labels \textit{close} (the target adds a standardized-instrument qualifier) but all four judges label \textit{exact}. The judges returned only a label and confidence, not a rationale; the models treat the two as the same concept, while the curator marks the added specificity. LLMs adjudicate at the level of ``same clinical concept?'' rather than ``does the target add specificity?'', which the OMOP community treats as material to the tier. Tellingly, \textit{close} is also where the two curators agree least (on the small overlap), consistent with genuine ambiguity in the tier, which motivates routing \textit{close}-boundary rows to human review.

\textbf{Limitations.} Our findings are preliminary and several load-bearing analyses are small. (i) The Claude-vs-jury accuracy difference rests on 10 discordant pairs and is not robust ($p$ 0.021$\to$0.34 under two flips); we claim comparability, not a win. (ii) Vote-margin threshold selection did not yield a held-out accuracy gain in these five 70/30 splits, so we report the matched-coverage comparison as the defensible signal and do not present a deployment threshold. (iii) The panel mixes two strong and two weaker judges, and DeepSeek was handicapped by a 500-token budget (35 malformed responses), so we do not claim a general ``ensembles do not help'' result. (iv) Gold comes primarily from one curator, with a 34-row (5 \textit{close}) overlap, so the human-agreement observation is suggestive only. (v) The OHDSI probe's gold is heuristic. Confirming the disagreement-as-triage hypothesis requires a larger multi-curator benchmark, a matched-strength jury, reasoning models at non-truncating budgets, held-out threshold selection at larger $N$, and a continuous disagreement signal.

% =========================================================================
\section{Conclusion}
\label{sec:conclusion}
% =========================================================================
We studied biomedical mapping-quality assessment as selective prediction on a 220-row expert-graded benchmark. A strong single model is at least comparable to a four-model jury (numerically similar on cost-$\kappa$ across five weightings), and multi-model disagreement is a stronger triage signal than verbalized confidence at matched coverage, though its operating-point benefit did not demonstrate a held-out gain in this experiment. The takeaway is a hypothesis to test at scale: label with a strong single model and flag disagreement rows for curator review. We release the benchmark, prompts, cost matrix, and code at \repourl{}. Graded labels are not protected health information; source mappings are public under the originating dataset's release.

% =========================================================================

\balance
% =========================================================================
\bibliographystyle{IEEEtran}
\bibliography{references}
\end{document}